\documentclass[11pt]{article}
\usepackage[T1]{fontenc}
\usepackage[utf8]{inputenc}
\usepackage{lmodern}
\usepackage[margin=1in]{geometry}
\usepackage{amsmath,amssymb,amsthm,booktabs,graphicx,microtype}
\usepackage[authoryear,round]{natbib}
\usepackage[font=small,labelfont=bf]{caption}
\usepackage{pgfplots}
\pgfplotsset{compat=1.17}
\definecolor{ink}{HTML}{153D59}
\definecolor{jade}{HTML}{00776E}
\definecolor{rust}{HTML}{AD451B}
\usepackage[colorlinks=true,allcolors=ink]{hyperref}
\hypersetup{pdfauthor={Shree Murthy, Rohan Pandey},pdftitle={When Value Differences Lose Precision in Continuous-Time Reinforcement Learning}}
\newtheorem{proposition}{Proposition}
\newcommand{\JvpGainThree}{+0.532}
\newcommand{\JvpRawGainThree}{+435.5}
\newcommand{\JvpGainSeven}{+0.241}
\newcommand{\JvpRawGainSeven}{+308.1}
\newcommand{\AuditRuns}{2250}
\newcommand{\HeldOutSeeds}{30}
\newcommand{\ScalingSlopeLow}{0.442}
\newcommand{\ScalingSlopeHigh}{0.458}

\title{\textbf{When Value Differences Lose Precision in\\ Continuous-Time Reinforcement Learning}}
\author{%
  Shree Murthy\\
  Independent Researcher\\
  \href{mailto:shreesmurthy@gmail.com}{\texttt{shreesmurthy@gmail.com}}
  \and
  \href{https://rohan-pandey1729.github.io/developerFolio/}{Rohan Pandey}\\
  Independent Researcher\\
  \href{mailto:rpande.1729@gmail.com}{\texttt{rpande.1729@gmail.com}}}
\date{December 2026}
\begin{document}
\maketitle
\begin{abstract}
In continuous-time reinforcement learning, a critic may have to estimate how fast its value changes from two observations a few milliseconds apart. At low precision, both values can round to the same number. We study two ways to avoid subtracting them. The first uses the slope of the value function at the initial state. With emulated seven-bit fraction precision, this tangent improves mean normalized return by $0.241$ on a 512\,Hz linear quadratic regulator but reduces it by $0.640$ in a pricing task. In pricing, even a short interval can contain a large jump in the firm's posted price, making the initial slope a poor guide to the change in value. Our second approach propagates the entire change through the network using computational divided differencing. In a separate implementation with 30 fresh paired seeds, this secant retains the regulator gain and raises seven-bit pricing return from $0.292$ with the tangent to $0.894$, matching the finite difference to three decimals. At three bits, its advantage over the finite difference in pricing remains uncertain. Evaluating the value network in single precision during target construction also works well at seven bits.

\end{abstract}
\section{Introduction}
Suppose a critic assigns values of $1.000$ and $1.004$ to two successive states, observed a millisecond apart. Their difference implies a rate of four units per second. With three binary fraction bits, both values round to one. A more accurate division will still return zero. If instead the two values straddle a rounding boundary, a change of one representable step near one can produce a rate of $125$.

Why estimate a rate in the first place? In a smooth control problem, the effect of the first action on total return typically shrinks with the time the agent holds it. This makes it difficult to distinguish actions by their values. Advantage updating and related methods express the effect of an action per unit time \citep{baird1994,tallec2019robust}. The rate can remain informative as the interval shrinks, even as the subtraction needed to estimate it loses precision.

One way around the subtraction is to ask how steeply the critic's value changes in the direction the state moved. We can compute this tangent in a single forward pass through the network. In a linear quadratic regulator (LQR), the substitution works well. Even after we give both estimators the same single-precision arithmetic for assembling the target, the tangent improves mean normalized return by $0.532$ at three fraction bits and $0.241$ at seven bits.

In a pricing task the same substitution costs $0.640$ at seven bits. What makes pricing different? The regulator's state moves continuously. A firm, on the other hand, can replace its posted price at each decision, and that price enters the next observation. Even a millisecond later, the new price may lie well outside the region where the initial slope is accurate.

This observation suggests keeping the full change in value while avoiding the subtraction of two rounded predictions. We use computational divided differencing \citep{reps2003,vavasis2013} to carry the change from one layer of the critic to the next. In exact arithmetic the resulting secant recovers the finite difference even when the price jumps. We test how much of this benefit survives rounding in a second implementation with fresh seeds.

The interval itself also matters. With a known value function we can ask how frequently to sample before rounding outweighs the benefit of a shorter step. Across five related regulators, each additional fraction bit raises the fitted frequency of minimum rate error by about 36--37\%. A learner faces a different choice. Holding an action longer gives the state time to move, but also changes the data the learner sees. We therefore measure the effect of holding separately for the finite difference and the tangent.

\section{What the critic estimates}\label{sec:setup}
At an event the learner observes $s$ and selects $a$. The simulator holds $a$ for $\tau>0$ seconds, returns the next observation $s'$ and accumulates discounted reward $R=\int_0^\tau e^{-\rho t}r_t\,dt$. Write $g=e^{-\rho\tau}$. For a fixed value function $V$, the sampled rate is
\begin{equation}\label{eq:fd}
 Y_F(V)=\frac{R+gV(s')-V(s)}{\tau}
 =\frac R\tau+g\,\frac{V(s')-V(s)}{\tau}
 +\frac{\operatorname{expm1}(-\rho\tau)}{\tau}V(s).
\end{equation}
The second expression is an identity. Evaluating $\operatorname{expm1}(x)=e^x-1$ directly preserves the small discount correction. It leaves the difference of the two values intact.

\paragraph{The matched comparison.}
We want to change how we compute the value increment without also changing how we compute the discount. Let $V_b$ denote a critic evaluated with $b$ stored fraction bits. Our matched finite difference (FD) uses the right-hand side of (\ref{eq:fd}) with $V_b$. The alternative forms the chord velocity $v=(s'-s)/\tau$ in single precision (FP32) and propagates it through the critic as a Jacobian-vector product (JVP). Its target is
\begin{equation}\label{eq:jvp}
 Y_J=R/\tau+gJ_b(s,v)+\operatorname{expm1}(-\rho\tau)V_b(s)/\tau.
\end{equation}
Both methods assemble the rate in FP32. The earlier baseline, denoted legacy DAU, also rounds intermediate discount, reward, difference and division operations. It is a staged implementation inspired by deep advantage updating (DAU). Comparing JVP to this baseline alone changes more than the estimator.

\paragraph{What is rounded.}
We retain the FP32 exponent range and round to nearest, ties to even. The two hidden layers each have 64 tanh units. We round weights, biases, network inputs, affine outputs and activations, using straight-through gradients for training. We use FP32-backed PyTorch arithmetic for matrix products. Master weights, optimizer states and parameter updates remain in FP32. If $Q_b$ denotes rounding and $h$ a rounded hidden activation, its tangent is
\[
 d_{\rm out}=Q_b\big((1-h^2)\odot Q_b(Q_b(W)d_{\rm in})\big),
 \qquad d_0=Q_b(v).
\]
The final linear layer propagates the tangent without a bias. This computes a rounded version of the smooth chain rule. The literal derivative of a staircase would be zero almost everywhere. The experiment emulates precision at selected operations and does not measure native low-bit throughput.

\paragraph{Holding an action.}
We call merging consecutive event intervals under one action \emph{coalescing}. We add their rewards with the appropriate discount offsets and stop at the first event reaching a duration threshold or at episode end. The multiplier $c=0$ keeps each event, while $c=1$ applies the default rule in Appendix~\ref{app:protocol}. We refer to the combination of tangent estimation and coalescing as PACE. A held trajectory may contain far fewer training transitions even when the optimizer takes the same number of steps.

\paragraph{Learning and evaluation.}
We first fit a state value on multi-event returns collected by a behavior policy. We then freeze the value network and compute rate targets once. We fit a second critic on state and action while updating an actor to favor high predicted rates. In the matched FD and JVP comparisons without holding, the behavior data, value-stage training and random initialization are identical. We change the rate targets while keeping clipping and downstream update budgets fixed. This is a staged policy improvement experiment. The learned actor is evaluated on a common fixed clock within each task. For example, 512\,Hz refers to the mean arrival intensity during training. We pair methods by seed and report returns relative to task-specific reference policies as well as unnormalized differences. Appendix~\ref{app:protocol} specifies the clocks, training budgets and scoring rules.

\section{Two sources of error}\label{sec:analysis}
\paragraph{How short is too short?}
Consider first a twice continuously differentiable deterministic trajectory under a fixed action. Write $q_V(s,a)=r(s,a)+\nabla V(s)^\top f(s,a)-\rho V(s)$ for the instantaneous rate, with drift $f$. Over a short interval, the exact sampled rate differs from $q_V$ by at most order $\tau$. A fixed error in either endpoint value, by contrast, is divided by $\tau$.

\begin{proposition}\label{prop:bound}
Let $F(t)=\int_0^t e^{-\rho u}r(s_u,a)\,du+e^{-\rho t}V(s_t)$ with $\rho\geq0$. Assume $s_0=s$, $\dot s_t=f(s_t,a)$ and $t\mapsto r(s_t,a)$ is right-continuous at zero. Suppose $F$ and $V$ are twice continuously differentiable and $|F''|\leq L$ on $[0,\tau]$. Let $\widehat Y_F$ use exact outer arithmetic and endpoint errors of magnitude at most $\epsilon$. If $\|\nabla^2 V\|_{\mathrm{op}}\leq H$ along the chord and $Y_J^*$ uses the smooth derivative at $s$, then
\begin{align}
 |\widehat Y_F-q_V(s,a)|&\leq L\tau/2+(1+g)\epsilon/\tau,\label{eq:balance}\\
 |Y_J^*-Y_F(V)|&\leq gH\|s'-s\|^2/(2\tau).\label{eq:chord}
\end{align}
\end{proposition}

Appendix~\ref{app:proof} gives the proof. Suppose a common $L>0$ holds over the intervals compared and output rounding gives $\epsilon=C2^{-b}$ with fixed $C>0$. Since $g\leq1$, a simpler upper bound is $B(\tau)=L\tau/2+2\epsilon/\tau$. Its minimum over positive durations occurs at $\tau_*=2\sqrt{\epsilon/L}$. Thus $1/\tau_*$ scales as $2^{b/2}$. This exponent describes the relaxed bound. The measured error can have a different minimum because endpoint errors can cancel and the oracle rounds other operations too.

\paragraph{When is a tangent local?}
If the state moves at bounded speed, (\ref{eq:chord}) shrinks linearly with time. A displacement of order $\sqrt{\tau}$ allows an order-one remainder. A jump of fixed size can produce a remainder of order $1/\tau$. Even the input velocity can then be large. The distinction matters for pricing, where the agent's own price is part of the next observation. The chord bound applies to any observed endpoints of a smooth $V$. The time expansion in (\ref{eq:balance}) requires a smooth trajectory and need not hold across a jump or along a diffusion path. The rounded tangent introduces additional error, which we measure separately on fixed transitions.

\paragraph{Propagating the finite change.}
Can we avoid subtracting two rounded outputs while keeping the curvature along the chord? We apply computational divided differencing \citep{reps2003,vavasis2013} to the tanh critic. Start with $D_0=(s'-s)/\tau$. For each hidden layer compute both endpoint activations $h=\tanh z$ and $h'=\tanh z'$ and propagate the rate by
\begin{equation}\label{eq:secant}
 D_z=W D_{\rm in},\qquad
 D_{\rm out}=(1-h\odot h')\odot\frac{\tanh(\tau D_z)}{\tau}.
\end{equation}
The affine bias cancels in $z'-z=\tau D_z$. The identity $\tanh y-\tanh x=(1-\tanh x\tanh y)\tanh(y-x)$ then gives $D_{\rm out}=(h'-h)/\tau$ componentwise. Induction through the hidden layers and a final linear map recover the smooth network's exact finite difference in real arithmetic, even for a jump.

We call the propagated rate the \emph{secant} and substitute it for $J_b$ in (\ref{eq:jvp}). In the emulator we round both activation paths, the input velocity, the linear rate outputs, the tanh quotient and the resulting hidden rates. The exact identity need not survive rounding. The method avoids the final value subtraction but still forms a state difference and evaluates both endpoints.

\section{Results}\label{sec:results}
\subsection{More precision moves the error minimum to shorter intervals}
How much error would remain if the critic knew the optimal value function? In a two-state discounted LQR we evaluate the known optimal value before and after a constant action displaced by $0.40$ from the optimal initial action. We compare the rounded finite-difference rate with the instantaneous optimal advantage rate on the same 256 states. We vary the deterministic frequency $\lambda=1/\tau$ and use the legacy rounding sequence so the test includes rounding in the discount and reward. Appendix~\ref{app:oracle} specifies the grid.

\begin{figure}[htbp]
\centering
\begin{tikzpicture}
\begin{axis}[width=.94\linewidth,height=5.25cm,axis lines=left,axis line style={black!45},
 tick style={black!40},tick label style={font=\footnotesize},label style={font=\small},
 xmin=-1,xmax=12,ymin=-2,ymax=2.4,xtick={-1,1,3,5,7,9,11},
 xticklabels={0.5,2,8,32,128,512,2048},ytick={-2,-1,0,1,2},
 yticklabels={0.01,0.1,1,10,100},ymajorgrids,grid style={black!9},
 xlabel={Fixed frequency (Hz)},ylabel={Rate RMSE},
 legend style={draw=none,font=\footnotesize,at={(.52,1.05)},anchor=south,legend columns=3,column sep=8pt}]
\input{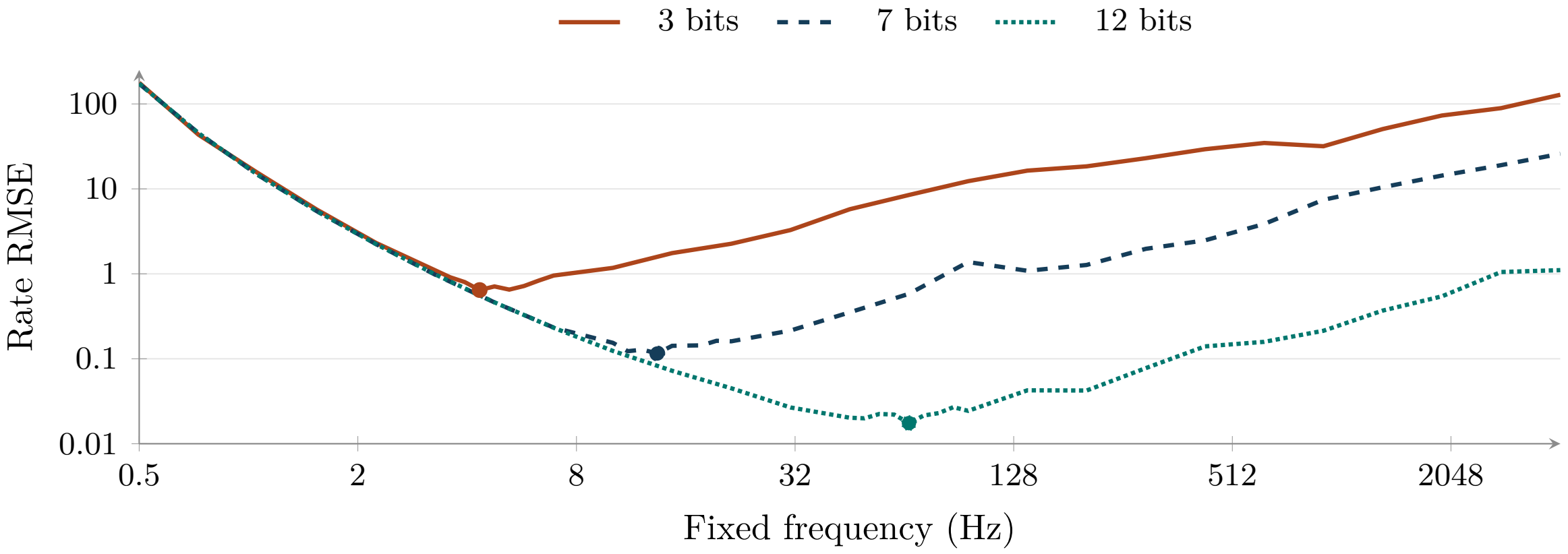}
\end{axis}
\end{tikzpicture}
\caption{Root mean square rate error with the known LQR value function. Dots mark the lowest measured errors on the refined grids. Both axes are logarithmic. Lines connect evaluated frequencies for three of the fifteen widths in the base system.}
\label{fig:oracle}
\end{figure}

At three bits the smallest observed error occurs at $4.33$\,Hz. At seven bits it occurs at $13.36$\,Hz, and at twelve bits at $65.88$\,Hz (Figure~\ref{fig:oracle}). Increasing frequency beyond the minimum can undo the initial improvement. For each system we fit $\log_2\lambda_{\min}=\alpha b+\beta$ by least squares. All 75 minima lie inside the search range. Across changes to stability, discount, reward scale and the state distribution, $\alpha$ ranges from $\ScalingSlopeLow$ to $\ScalingSlopeHigh$ (Table~\ref{tab:scaling}). In a descriptive check, slopes range from $0.298$ to $0.395$ over widths 2--7 and from $0.491$ to $0.536$ over widths 12--23. The full-grid slope thus averages over a steeper rise at higher precision. All five variants share the same underlying control problem, and the frequency that minimizes rate error need not maximize policy return.
\begin{table}[htbp]
\centering
\small
\caption{Log-frequency fits for five related LQR systems. Boundary hits count minima at either end of the frequency grid.}
\label{tab:scaling}
\begin{tabular}{lrrr}
\toprule
LQR variant & Slope & $R^2$ & Boundary hits \\
\midrule
Base & 0.455 & 0.988 & 0 \\
Discount & 0.444 & 0.986 & 0 \\
Gaussian & 0.442 & 0.984 & 0 \\
Reward & 0.449 & 0.986 & 0 \\
Stable & 0.458 & 0.989 & 0 \\
\bottomrule
\end{tabular}
\end{table}

\subsection{What does holding add to the tangent?}
We used 50 paired seeds per width (three and seven bits) for LQR at 256 and 512\,Hz, CartPole and Pendulum under bursty arrivals, and pricing at 160\,Hz. We crossed the legacy or tangent estimator with a single event or a longer hold. We fixed the training budget and clipped rate targets to $[-100,100]$.

At 512\,Hz and three bits, the mean normalized LQR score rose from $0.142$ under legacy DAU to $0.799$ with the tangent alone. Adding the hold reduced it to $0.177$. Even the small apparent advantage of the combination over legacy DAU depends on the metric. The combination earned a lower raw return ($-1{,}163$ versus $-830$). The normalized score assigned zero to 39 of 50 combined runs and 13 of 50 legacy runs, hiding how poorly the worst policies performed. Only seven tangent-only runs reached the floor.

The ordering differed across tasks. On CartPole the combination improved on legacy DAU by $0.262$ at three bits and $0.270$ at seven bits, but its advantage over holding alone remained uncertain. At 160\,Hz in pricing, holding alone exceeded the combination by $0.193$ and $0.839$, respectively. The LQR comparison still confounds the tangent with FP32 assembly.

\subsection{The tangent still helps in LQR with matched arithmetic}
We repeated the comparison with \HeldOutSeeds{} fresh paired seeds, holding disabled and a new FD control using exactly the outer arithmetic of (\ref{eq:jvp}). Table~\ref{tab:mechanism} gives means and floor counts. We report paired bootstrap intervals and Holm-adjusted tests throughout (Appendix~\ref{app:inference}). At three bits changing only the outer arithmetic in the rate target improved the score by $0.083$ (pointwise 95\% interval $[0.051,0.117]$). At seven bits the mean improvement was $0.067$ and did not survive multiplicity correction.
\begin{table}[htbp]
\centering
\small
\caption{Held-out 512 Hz LQR means (30 seeds, no coalescing). Floor counts give the number of seeds with a normalized score of zero.}
\label{tab:mechanism}
\begin{tabular}{rlrrr}
\toprule
Bits & Estimator & Normalized & Raw & Floor \\
\midrule
3 & Legacy DAU & 0.146 & -802.3 & 7/30 \\
3 & Matched FD & 0.229 & -727.2 & 6/30 \\
3 & Quantized JVP & 0.761 & -291.8 & 5/30 \\
3 & FP32 FD & 0.817 & -238.9 & 5/30 \\
7 & Legacy DAU & 0.504 & -647.0 & 11/30 \\
7 & Matched FD & 0.571 & -558.2 & 10/30 \\
7 & Quantized JVP & 0.812 & -250.1 & 5/30 \\
7 & FP32 FD & 0.795 & -270.0 & 6/30 \\
\bottomrule
\end{tabular}
\end{table}

Replacing matched FD with the tangent improved the score by $\JvpGainThree$ and $\JvpGainSeven$ (Table~\ref{tab:contrasts}). The tangent won 23 pairs at three bits and 25 at seven bits, with four ties at each width. The raw improvements were $\JvpRawGainThree$ $[275.9,579.1]$ and $\JvpRawGainSeven$ $[130.3,506.5]$. Both raw comparisons survived Holm correction ($p=0.00055$ and $0.0334$, respectively). Raising the critics to FP32 while keeping the actor quantized also produced high returns with FD. These data provide no clear reason to prefer the tangent over FP32 FD.
\begin{table}[htbp]
\centering
\small
\caption{Held-out LQR differences in normalized return with pointwise 95 percent paired bootstrap intervals and Holm-adjusted p-values. The interaction is the change in the JVP advantage when holding is enabled.}
\label{tab:contrasts}
\begin{tabular}{rlrrr}
\toprule
Bits & Contrast & $\Delta$ & 95\% CI & Holm p \\
\midrule
3 & JVP vs. matched FD & +0.532 & [+0.393, +0.662] & 0.000145 \\
3 & JVP/hold interaction & -0.745 & [-0.967, -0.513] & 0.00025 \\
7 & JVP vs. matched FD & +0.241 & [+0.112, +0.385] & 0.0052 \\
7 & JVP/hold interaction & -0.296 & [-0.455, -0.152] & 0.00551 \\
\bottomrule
\end{tabular}
\end{table}

\paragraph{What changed on the same transitions?}
We froze each trained value network and replayed the observations through a smooth copy using its master weights in double precision. The replay states and chord velocity originate in FP32, so the smooth discrepancy can include input rounding. At three bits, matched FD differed from smooth FD by a mean within-seed root mean square error (RMSE) of $72.30$. The additional gap between legacy and matched FD was $2.68$. By comparison, the smooth tangent differed from smooth FD by just $0.039$, and the rounded tangent differed from the smooth tangent by $0.32$. At seven bits the error in matched FD fell to $19.80$, still far larger than the $0.040$ gap between the two smooth targets. The legacy and matched targets differed by $1.29$, and rounding the tangent contributed a discrepancy of $0.022$.

This pattern is consistent with amplification of rounding errors in nearby values. The first discrepancy includes rounding throughout the network and cannot isolate the final subtraction. The four RMSEs compare pairs of targets and do not add up to a variance decomposition.

\subsection{The comparison reverses in pricing}\label{sec:pricing}
In the pricing task a firm posts a price against a programmed rival. At seven bits the mean normalized return was $0.926$ for matched FD and $0.285$ for the tangent. Only one of 30 pairs favored the tangent and one tied. The raw return also fell by $0.754$ (pointwise 95\% interval $[-0.922,-0.574]$, Holm-adjusted $p=0.00014$; Table~\ref{tab:boundaries}). The three-bit pricing interval includes sizable effects in either direction. The CartPole interval is narrower, but both means were close to the score floor ($0.039$ and $0.044$). Neither result establishes equality.
\begin{table}[htbp]
\centering
\small
\caption{Held-out JVP minus matched FD without coalescing (30 paired seeds per row). Pointwise 95 percent paired bootstrap intervals and Holm-adjusted p-values refer to normalized returns. Raw differences use task-specific units.}
\label{tab:boundaries}
\begin{tabular}{lrrrrr}
\toprule
Task & Bits & Norm. $\Delta$ & 95\% CI & Holm p & Raw $\Delta$ \\
\midrule
Pricing (160 Hz) & 3 & -0.037 & [-0.260, +0.182] & 1 & -0.027 \\
Pricing (160 Hz) & 7 & -0.640 & [-0.782, -0.488] & 0.000145 & -0.754 \\
CartPole & 3 & +0.005 & [-0.063, +0.057] & 1 & +0.413 \\
\bottomrule
\end{tabular}
\end{table}

A short event interval need not imply a small price change. The new observation includes the firm's chosen price, and the rival's training noise scales with the square root of elapsed time for short intervals. On the seven-bit pricing replay, smooth tangent and smooth FD targets differed by $85.12$ RMSE. Matched FD and smooth FD differed by $34.54$. Even with FP32 critics in a separate 12-seed diagnostic, mean pricing scores were $0.347$ for the tangent and $0.922$ for FD. These within-task comparisons implicate the local approximation. The rate errors have different units across tasks. We examine the pricing coordinates separately below.

\subsection{Holding can help one estimator and hurt the other}
\begin{figure}[htbp]
\centering
\begin{tikzpicture}
\begin{axis}[width=.94\linewidth,height=5.75cm,xmin=-.84,xmax=.84,ymin=-.5,ymax=4.5,
 axis lines=left,axis line style={black!40},tick style={black!35},xtick={-.8,-.4,0,.4,.8},
 ytick={0,1,2,3,4},yticklabels={CartPole 3 bits,Pricing 7 bits,Pricing 3 bits,LQR 7 bits,LQR 3 bits},
 tick label style={font=\footnotesize},xlabel={Change in normalized return with holding},label style={font=\small},
 legend style={draw=none,at={(.5,1.02)},anchor=south,legend columns=2,column sep=12pt,font=\small}]
\draw[black!45,dashed] (axis cs:0,-.5) -- (axis cs:0,4.5);
\addlegendimage{thick,ink,mark=square*}\addlegendentry{Matched FD}
\addlegendimage{thick,rust,mark=*}\addlegendentry{Quantized JVP}
\input{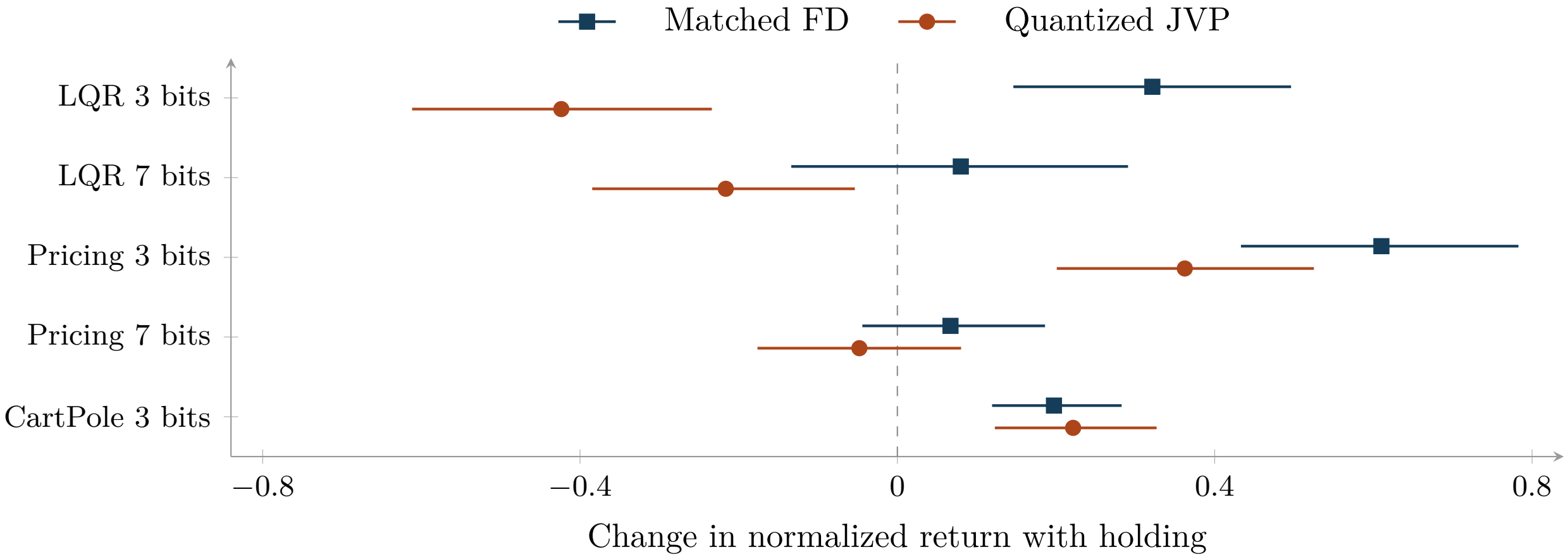}
\end{axis}
\end{tikzpicture}
\caption{Effect of holding within each estimator. Each marker is a mean paired difference ($c=1$ minus $c=0$) across 30 held-out seeds. Lines show pointwise 95\% paired bootstrap intervals. Right of zero favors holding. The interaction compares the two changes within a row.}
\label{fig:holds}
\end{figure}

For each estimator we compared the default hold with one action per event on the same seed set (Figure~\ref{fig:holds}). At three bits on LQR the hold raised matched FD by $0.321$ and reduced JVP by $0.424$. Their difference in changes was $-0.745$. The interaction remained negative at seven bits (Table~\ref{tab:contrasts}). Adding the gains measured for the two interventions separately would therefore overstate the benefit of combining them on the normalized scale. In raw-return units, at three bits, holding changes JVP by $-586.3$ (95\% interval $[-853.5,-323.0]$, adjusted $p=0.00357$) and FD by $+169.8$ ($[-81.4,411.3]$, adjusted $p=1$). Thus the JVP degradation is robust to scoring choice, whereas the positive FD effect is not resolved in raw returns.

At three bits on LQR, holding reduced the mean number of JVP training transitions from $9{,}829$ to $86$. Mean duration rose from $0.002$ to $0.223$ seconds and the smooth tangent discrepancy increased from $0.039$ to $7.41$. Meanwhile the gap between matched FD and smooth FD fell from $72.30$ to $2.10$, and the trace of the state covariance increased from $0.396$ to $0.875$. Holding improved the conditioning of the difference while making the local approximation worse and changing which states the behavior policy visited. We cannot attribute the deterioration solely to Taylor error. Shortening the default threshold to one quarter raised mean return from $0.338$ to $0.622$, but that contrast did not survive correction. The sweep cannot establish an optimal threshold.

In three-bit pricing, holding helped both estimators, by $0.610$ for FD and $0.362$ for JVP. In three-bit CartPole the corresponding gains were $0.197$ and $0.221$. Both CartPole changes survived correction. This gives a more specific interpretation of the earlier CartPole result. The improvement can be obtained with holding even when the target still uses a finite difference.

A shorter hold also gives FD a competitive alternative. At one quarter of the default threshold, matched FD scored $0.682$ and $0.820$ on LQR at three and seven bits. In an exploratory reanalysis, the paired differences for unheld JVP minus this shorter-hold FD were $+0.079$ $[-0.104,0.264]$ and $-0.007$ $[-0.105,0.075]$. Neither interval rules out a benefit in either direction. This comparison changes the training trajectories.

\subsection{A secant retains the LQR gain and closes the seven-bit pricing gap}
\label{sec:secant}
We tested whether retaining the finite change in (\ref{eq:secant}) could address both failure modes. A separate NumPy implementation repeated the comparison without holding on 30 new paired seeds. The tangent minus FD differences were $+0.515$ and $+0.201$ on LQR and $-0.602$ in seven-bit pricing. The reversal thus recurs with different code and random streams.

\begin{table}[htbp]
\centering
\small
\caption{Mean normalized returns in the NumPy replication (30 paired seeds, no holding). Target FP32 evaluates the same value weights in single precision for FD. Critics FP32 trains both critics in single precision. The actor retains the listed width.}
\label{tab:secant}
\begin{tabular}{lrrrrrr}
\toprule
Task & Bits & FD & JVP & Secant & Target FP32 & Critics FP32 \\
\midrule
LQR & 3 & 0.207 & 0.722 & 0.721 & 0.686 & 0.811 \\
LQR & 7 & 0.605 & 0.806 & 0.806 & 0.806 & 0.807 \\
Pricing & 3 & 0.338 & 0.120 & 0.527 & 0.661 & 0.893 \\
Pricing & 7 & 0.894 & 0.292 & 0.894 & 0.894 & 0.908 \\
CartPole & 3 & 0.001 & 0.007 & 0.017 & 0.018 & 0.149 \\
\bottomrule
\end{tabular}
\end{table}

\paragraph{Which price moved?}
On ten additional seven-bit pricing seeds we recomputed the smooth Taylor remainder per second after keeping only one coordinate of the observed displacement. With and without rival noise, the own-price displacement alone reproduced the full root mean square remainder to two decimal places in all 20 cases. The rival-only value rounded to $0.00$ throughout. This localizes the approximation error on these transitions. It does not isolate the effect of each coordinate on policy return.

\paragraph{How much does the secant recover?}
Of the six planned comparisons, four gave clear gains. The secant improved on FD by $0.515$ $[0.383,0.640]$ and $0.201$ $[0.093,0.329]$ on three- and seven-bit LQR. In pricing it improved on the tangent by $0.408$ $[0.247,0.574]$ and $0.602$ $[0.467,0.738]$, respectively. All four gains survived Holm correction for both normalized and raw returns. At seven bits in pricing the estimated secant advantage over FD was close to zero ($0.000$ to three decimals, interval $[-0.014,0.015]$). At three bits the expected gain over FD was unresolved ($+0.189$ $[-0.070,0.427]$). No equivalence margin was specified.

\paragraph{Why not use FP32?}
Evaluating the same trained value weights in FP32 only when constructing FD targets gave nearly identical mean scores to the secant at seven bits (Table~\ref{tab:secant}). In three-bit pricing this change yielded $0.661$, above the secant's $0.527$. Training both critics in FP32 raised the mean further to $0.893$. On CartPole, 28 of 30 secant runs scored zero. Avoiding a value subtraction cannot by itself remedy poor policies across tasks.

\section{Related work}
\paragraph{Time resolution.}
Advantage updating addresses the small action gap at short time steps \citep{baird1994,tallec2019robust}. Continuous-time $q$-learning also gives a rate interpretation to action quality in diffusion models \citep{jia}. A separate reason to avoid very fine sampling arises with a fixed budget of observations. Sampling each trajectory more frequently can leave fewer independent trajectories \citep{zhang2023temporal}. Our oracle grid uses the same states at each frequency. Its error minimum can therefore arise without a reduction in the number of independent trajectories.

\paragraph{Derivatives from observed transitions.}
The first-order deterministic PhiBE construction of \citet{zhu2026phibe} estimates drift from a state displacement and applies the value gradient to that estimate. This is the same local derivative used here before rounding. PhiBE-Q and PhiBE-PI develop off-policy continuous-time control from discrete increments, with analysis of temporal discretization and, for PhiBE-PI, the effect of finite sample size \citep{zhu2026phibeq,yao2026phibepi}. We instead retain the interval reward and finite-step discount factors in a staged actor--critic target and isolate finite-mantissa error. Appendix~\ref{app:proof} gives the precise local relation. Our pricing result concerns a first-order tangent applied directly to a sampled transition. It does not test the stochastic or higher-order versions of PhiBE or reproduce their control algorithms.

\paragraph{Precision and repetition.}
The loss of relative accuracy when subtracting inexact nearby quantities is a classical numerical issue \citep{higham}. Finite-wordlength effects in sampled-data control also motivate better-conditioned parameterizations \citep{li1993wordlength}. \citet{bjorck2021lowprecision} study half-precision soft actor--critic training, while \citet{cai2026cosr} address low-precision parameter updates and optimizer states in multitask RL. We keep the optimizer in single precision and study how division by elapsed time amplifies errors in the target. Action repetition has precedent in methods that learn hold durations \citep{tempo} and that adapt to state changes during a hold \citep{park2021sar}. We fix the hold rule as a function of precision so we can test how repetition affects each estimator without learning a separate hold policy.

\paragraph{Finite changes through networks.}
Computational divided differencing propagates changes through programs \citep{reps2003,vavasis2013}. \citet{matsubara2020} use discrete differentiation in neural models of physical systems. DeltaPass studies mixed responses to weight updates \citep{zhao2026}. Here the weights are fixed during target construction. We study changes in the input state per unit time and compare their effects on a subsequently trained policy.

\section{Discussion and limitations}
The time between decisions alone tells us little about whether to use a tangent. A more useful starting point is to compare two errors on the same saved transitions. Using the critic's master weights, we first recompute the finite difference at higher precision and measure how much the target changes. We then compare that reference with the tangent at the same high precision. In the regulator the first discrepancy dominates. In seven-bit pricing the second is larger. These comparisons tell us how well we reproduce the learned critic's finite difference. Even an accurate derivative of that critic may be a poor estimate of the true value gradient.

Where single precision is affordable, our results favor trying it first during target construction. At seven bits this simple change performed about as well as the secant on both tasks. The secant requires two activation paths, and our emulation gives us no evidence of a speed advantage on low-precision hardware.

We studied small simulations at selected precisions. Our learner fits its critics in stages using data from a fixed behavior policy. In LQR that policy benefits from a controller derived from the known solution. In pricing the rival follows a fixed rule and we remove its training noise at evaluation. Holding an action longer changes the states visited and the number of distinct examples per update, so its effect on return is difficult to separate from its effect on numerical error.

A direct test of the pricing explanation would cap the firm's price change per decision during training and vary the rival's noise independently. If large price changes account for the tangent's poor performance, tightening the cap should narrow both the discrepancy on saved transitions and the gap in policy returns. Until we test that link, we would use replay to diagnose errors in the target and evaluate the resulting policies separately.

\paragraph{Use of AI tools.}
We used Claude Code and OpenAI Codex to assist with experiments, analysis, figure preparation, consistency checks and drafting. The authors take full responsibility for the content.

\small
\setlength{\bibsep}{3pt}
\bibliographystyle{plainnat}
\bibliography{references}
\clearpage
\appendix
\section{Rate errors and the local approximation}\label{app:proof}
\begin{proof}[Proof of Proposition~\ref{prop:bound}]
Right continuity makes the right derivative of the reward integral at zero equal to $r(s,a)$. The product and chain rules give $F'_+(0)=r(s,a)+\nabla V(s)^\top f(s,a)-\rho V(s)$. Hence
\[
 Y_F(V)-q_V(s,a)=\frac{1}{\tau}\int_0^\tau(\tau-u)F''(u)\,du,
\]
whose magnitude is at most $L\tau/2$. If the endpoint errors are $e_0,e_1$, the additional signed error is $(ge_1-e_0)/\tau$. The triangle inequality gives (\ref{eq:balance}) without an independence assumption.

Write $d=s'-s$. For twice continuously differentiable $V$ on a neighborhood of the chord,
\[
 V(s')-V(s)-\nabla V(s)^\top d
 =\int_0^1(1-u)d^\top\nabla^2 V(s+ud)d\,du.
\]
Only the middle term of (\ref{eq:fd}) changes in the smooth tangent target. Multiplying this remainder by $g/\tau$ and taking its absolute value yields (\ref{eq:chord}).
\end{proof}

For the relaxed bound, $B'(\tau)=L/2-2\epsilon/\tau^2$ vanishes at $\tau_*$ and $B''(\tau)=4\epsilon/\tau^3>0$. This minimization assumes the same constants across candidate durations. It gives no guarantee about the return of a trained policy.

\paragraph{Rounding and approximation are distinct.}
For a smooth reference $V$ and $J=\nabla V(s)^\top v$, the tangent with rounded evaluations and exact assembly satisfies
\[
 Y_J-Y_F(V)=(Y_J^*-Y_F(V))+g(J_b-J)
                 +\frac{g-1}{\tau}(V_b(s)-V(s)).
\]
Since $(1-g)/\tau\leq\rho$, the coefficient of the last error remains bounded. This identity gives no uniform bound on $J_b-J$. Subtraction of stored states to obtain $v$ can also lose information. The emulator computes this difference in FP32.

\paragraph{Relation to a local generator residual.}
To isolate discounting, use the same interval-average discounted reward in a first-order local residual $Y_{\rm loc}=R/\tau+J-\rho V(s)$. Then
\[
 Y_J^*-Y_{\rm loc}=(g-1)J+
       \left(\frac{g-1}{\tau}+\rho\right)V(s).
\]
The absolute difference is at most $\rho\tau|J|+\rho^2\tau|V(s)|/2$ by Taylor's theorem for the exponential. It is first order for bounded $J$ and $V$. This comparison holds the reward convention fixed. It does not measure policy performance against a separate PhiBE solver.

\section{Oracle construction}\label{app:oracle}
For $\dot s=As+Ba$ we use running reward $-s^\top Qs-Ua^2$ with
\[
 A=\begin{pmatrix}0&1\\1.5&-0.2\end{pmatrix},\quad
 B=(0,1)^\top,\quad Q=\operatorname{diag}(2,0.5),\quad U=0.25,\quad \rho=0.25.
\]
The discounted Riccati solution $P$ uses $A-\rho I/2$. With $K=-U^{-1}B^\top P$ the unconstrained solution has $V^*(s)=-s^\top Ps$. Substitution into $q_V$ and completion of the square give $q_{V^*}(s,a)=-U(a-Ks)^2$. We hold $a=Ks+0.40$ from the initial state. The simulator evaluates the constant-input linear flow, clipping each state coordinate to $[-20,20]$ at the endpoint and the five Gauss--Legendre reward quadrature nodes. The Riccati reference remains unconstrained. The smooth tangent minus the smooth FD target for this quadratic equals $g\,d^\top P d/\tau$.

We draw 256 states uniformly from $[-1.4,1.4]^2$ with seed 2026. Four one-at-a-time variants replace the bottom row of $A$ by $(-1,-0.25)$, set $\rho=0.6$, triple both cost weights, or draw independent centered Gaussian coordinates with standard deviation $1.4/\sqrt{3}$. We use fraction widths $2$ through $12$, then $14,16,18,23$. For each width we evaluate 25 geometrically spaced frequencies from $0.5$ to $4096$\,Hz and refine with nine geometrically spaced points between the neighbors of the best coarse point. The optimum is the lowest measured RMSE over the union. The diagnostic rounds values, reward, discount, duration, the discounted product, its difference from the initial value, the two quotients and their sum. Proposition~\ref{prop:bound} treats only the endpoint component.

\paragraph{Clipping sensitivity.}
Across all evaluated frequencies and widths, clipping is active only at the lowest frequency, $0.5$\,Hz, for nine of the 256 states in each of the base and reward-scaled systems and 19 in the Gaussian-state system. Re-evaluating those grid points without clipping leaves all 75 observed error minima unchanged. Thus the fitted precision--frequency slopes are not an artifact of the clipping rule. The check is reproducible with \path{results/publication/check_oracle_clipping.py}; it uses the archived oracle grids and requires no training.

\section{Training and evaluation protocol}\label{app:protocol}
\paragraph{Event clocks and exploration.}
For LQR we collect eight 2.4-second episodes at 256 or 512\,Hz. The other tasks use 16 episodes each. Pricing uses eight seconds at 160\,Hz in the main grid. These clocks draw exponential intervals with a $10^{-5}$ second floor and adjust the last interval to the horizon. CartPole and Pendulum use 3.5-second self-exciting Hawkes clocks with baseline $2.5$, excitation $32$, decay $36$ and intensity cap $180$. Evaluation uses neither the training clock nor the hold rule.

LQR states start uniformly on $[-1.2,1.2]^2$ and reset when the norm exceeds ten. Exploration mixes a uniform action on $[-6,6]$ with probability $0.25$ and noisy $0.72Ks$ feedback with Gaussian standard deviation $1.15$ clipped to that range. CartPole and Pendulum mix uniform actions (probability $0.28$) with noisy task heuristics. Pricing mixes uniform prices on $[0.15,1.55]$ (probability $0.35$) with a noisy best response clipped to $[0,2]$. Behavior actions are rounded before execution.

\paragraph{Pricing dynamics.}
For prices $p_i,p_j$, the firm earns $p_i z_i/(1+z_i+z_j)$ per unit time with $z_k=\exp((1-p_k)/0.25)$. The rival moves toward the grid best response to $p_i$ with decay factor $e^{-1.8\tau}$ on the previous deviation. Training adds Gaussian noise with standard deviation $0.03\sqrt{\min(\tau,1)}$ and clips the rival price to $[0.15,1.6]$. Discounted profit uses four-point trapezoidal integration along the interpolated rival price. The next observation contains the firm's new posted price. The rival does not learn.

\paragraph{Coalescing rule.}
At the start of a hold define $m=2.5\|s\|^2+k$ using the input observation, with $k=1$ for LQR and $1.5$ otherwise. At the tested low precisions the duration threshold in seconds is
\[
 0.65\,c\,2^{-b/2}\operatorname{clip}
 \left(\sqrt{(m+1)/3.5},0.7,1.8\right).
\]
The factor involving $m$ is a heuristic. We do not estimate the constants of Proposition~\ref{prop:bound} from data. A diagnostic sweep used $c\in\{0,0.25,0.5,1,2\}$ on LQR and pricing. The held-out study used zero and one, plus $0.25$ on LQR and $0.5$ on pricing.

\paragraph{Optimization.}
The value stage bootstraps from a target network, mixing in $6\%$ of the online parameters per step. Nominal return horizons are $0.45$ seconds for LQR and Pendulum, $0.40$ for CartPole and $1.20$ for pricing. We use Adam with batches of 256 sampled with replacement, gradient norm limit ten and critic learning rate $0.004$. LQR uses 260 value updates followed by 220 rate and actor updates with actor learning rate $0.003$. The other differential learners use 420 and 340 updates at the base budget with actor learning rate $0.0035$. Their actor loss adds half the mean squared distance to the best of 17 candidate actions according to the rate critic. FP32 critic references retain the low-precision actor.

\paragraph{Scoring.}
We compute six-second discounted returns on 64 LQR starts at steps of $0.04$ seconds and 20 starts per other task at steps of $0.05$ seconds. The raw return is the within-seed mean $G$. Given baseline and reference means $B,D$, we report
\[
 S=\operatorname{clip}\left((G-B)/\max(D-B,10^{-8}),0,S_{\max}\right).
\]
LQR uses zero action and clipped Riccati feedback with $S_{\max}=1.02$. Other tasks use $1.15$. Pendulum and CartPole compare random actions with heuristic controllers, scaling the CartPole heuristic by $1.45$. Pricing compares constant price two with a grid best response. The evaluation rival has no added noise. A score above one can indicate a return above the reference. A zero is a censored score and need not signal numerical failure.

\section{Study sequence and inference}\label{app:inference}
Earlier pilot and replication studies used seeds 0--9 and 10--59. The exploratory campaign used 60--109 for 5,980 training runs including sensitivity studies, with a 20-seed pricing subset. Its 140 normalized contrasts were defined during analysis. Higher target limits of $\pm500$ and $\pm2{,}000$ preserved the combined CartPole gain over legacy DAU at both widths. The Pendulum gain passed correction at all three limits at three bits, but not at seven. Doubling or quadrupling training yielded no adjusted significant gains in the eight budget comparisons.

The follow-up used 1,200 diagnostic trials (seeds 200--211) and 1,050 held-out trials (110--139). We separated random streams for clocks, initialization, exploration, rival noise where applicable and evaluation. This reduces incidental changes in random draws when actions are held longer. States and subsequent actions can still diverge. All \AuditRuns{} in-design trials had finite results. An export also contained 60 diagnostic jobs outside the design. We separated them by job identity before reproducing the summaries. This sequence is documented retrospectively and was not preregistered.

The unit of inference is a training seed. We bootstrap paired seed differences 30,000 times and report pointwise percentile intervals. For the interaction we first subtract the FD hold effect from the JVP hold effect within each seed. We compare the absolute sum of differences with 200,000 random sign flips using a plus-one correction. This two-sided test assumes sign symmetry under the null. We apply Holm's procedure \citep{holm} separately to the 140 exploratory contrasts, 29 held-out normalized contrasts and 28 held-out raw contrasts. An interval excluding zero can coexist with an adjusted $p$ above $0.05$. Uncertainty here concerns seed variation under the specified simulators.

\paragraph{Secant study.}
After debugging on seeds 300--304, we recorded six contrasts in commit \texttt{716571a} before archiving the results. This was a local analysis plan. Seeds 400--429 gave 750 policies across five task--width settings and five targets. Within each seed and setting the first four columns of scores in Table~\ref{tab:secant} share behavior data, fitted value weights, downstream initialization and minibatch draws. The last refits the value network and trains the rate critic at FP32. The replication uses 20,000 paired bootstrap draws and 100,000 sign flips with separate six-test Holm adjustments for normalized and raw outcomes. Other comparisons are exploratory. The shorter-hold reanalysis uses the same resampling counts on the original seeds 110--139.

For seeds 500--509 we collected pricing data and fitted a value network at each rival noise coefficient ($0.03$ and zero). For each displacement mask $m$ we set $u=m\odot(s'-s)$ and computed the root mean square of $[V(s+u)-V(s)-\nabla V(s)^\top u]/\tau$ with smooth master weights. This diagnostic omits the discount factor. Coordinate remainders need not add. The archived records and diagnostics are in \path{results/secant/}.

\paragraph{Reproduction.}
Code and data are available from the authors upon request.
The exploratory records are in \path{results/publication/records/} (runner \texttt{ddf0870}) and the first follow-up in \path{results/issue5_audit/}. The respective manifests report arm64, Python 3.15.3, PyTorch 2.16.0 and eight requested workers versus x86\_64, Python 3.12.16, PyTorch 2.16.0+cpu and four workers. Both list NumPy 2.5.5 and SciPy 1.18.1. Exact processor models were unrecorded. Run \verb+sh scripts/check_submission.sh+ to check the archives and paper without retraining.

\end{document}